\documentclass[a4paper,11pt,twocolumn,twoside]{article}
\usepackage{graphicx}
\usepackage{sepln_en}
\usepackage{fullname}
\usepackage[utf8]{inputenc}
\usepackage[english]{babel}
\usepackage{mathptmx}
\usepackage{stfloats}
\usepackage{url}

\newcommand{\citep}[1]{\cite{#1}}
\newcommand{\citet}[1]{\namecite{#1}}

\newsavebox{\shrinkb}
\newcommand{\shrinkbox}[2]{\sbox{\shrinkb}{#2}\ifdim\wd\shrinkb>#1\resizebox{#1}{!}{\usebox{\shrinkb}}\else\usebox{\shrinkb}\fi}

\title{Chain-of-Thought Breaks at Small Output Vocabularies\\While Direct Answers Survive}

\author{
\textbf{Tairan Fu$^1$,} 
\textbf{Carlos Arriaga$^2$,} 
\textbf{Javier Conde$^2$,}
\textbf{Thomas Hikaru Clark$^{3}$,} 
\textbf{Pedro Reviriego$^2$}  \\[2pt]
$^1$Department of Electronics, Information and Bioengineering, Politecnico di Milano, Italy \\
$^2$Information Processing and Telecommunications Center, \\ ETSI de Telecomunicación, Universidad Politécnica de Madrid, Spain \\
$^3$New York University, US \\
}

\seplntranstitle{La cadena de pensamiento se rompe con vocabularios de salida pequeños mientras las respuestas directas sobreviven}

\seplnkey{Vocabulary pruning, chain-of-thought, language model evaluation, token vocabularies.}

\seplnclave{Poda de vocabulario, cadena de pensamiento, evaluación de modelos de lenguaje, vocabularios de tokens.}

\firstpageno{1}

\seplnabstract{ Vocabulary pruning makes language models smaller and faster, but it is tested with direct-answer metrics. We ask what a small output vocabulary does to chain-of-thought (CoT) reasoning. The intervention acts at decoding time only: the model reads the prompt normally, but a logit mask lets it generate from only the lowest-index token identifier fraction $\alpha$ of its ordinary tokens, plus the few tokens needed to write the answer line. We test 21 checkpoints on MMLU, ARC-Challenge and GSM8K. First, with lowest-index kept sets, CoT performance degrades faster: on MMLU and ARC the median model-task pair keeps about half of its accuracy at $\alpha=0.05$ and under a fifth at $\alpha=0.01$, while direct letter answers of instruct checkpoints survive down to $\alpha=0.001$ (a lower bound, because the answer letters stay in the kept set). Second, the floor varies substantially between checkpoints and follows model version and post-training, not size. Third, at the smallest $\alpha$ most correct CoT answers are written before any reasoning is done. Fourth, at $\alpha=0.05$ a random set of tokens of the same size gives almost no correct answers (Qwen3.5-2B and 9B), while a set of the most frequent tokens does as well as or better than the lowest-index set (2B and 9B; the size of its gain on 9B GSM8K depends on 536 always-kept tokens), so the floor depends on which tokens are kept and not only on how many. We draw out what this means for evaluating vocabulary pruning: test with chain of thought, compare more than one way of choosing the kept tokens, and check stopping and parse rates, not only accuracy. }

\seplnresumen{La poda de vocabulario hace que los modelos de lenguaje sean más pequeños y rápidos, pero se evalúa con métricas de respuesta directa. Nos preguntamos qué efecto tiene un vocabulario de salida pequeño sobre el razonamiento en cadena de pensamiento (CoT). La intervención actúa solo en la decodificación: el modelo lee el prompt con normalidad, pero una máscara de logits le permite generar solo a partir de la fracción $\alpha$ de sus tokens ordinarios con los índices más bajos, más los pocos tokens necesarios para escribir la línea de respuesta. Evaluamos 21 puntos de control en MMLU, ARC-Challenge y GSM8K. En primer lugar, con conjuntos conservados de índices más bajos, el rendimiento de CoT se degrada más rápido: en MMLU y ARC, la mediana de los pares modelo-tarea conserva aproximadamente la mitad de su precisión en $\alpha=0.05$ y menos de una quinta parte en $\alpha=0.01$, mientras que las respuestas directas con letra de los puntos de control instruct sobreviven hasta $\alpha=0.001$ (una cota inferior, porque las letras de respuesta permanecen en el conjunto conservado). En segundo lugar, el suelo varía sustancialmente entre puntos de control y depende de la versión del modelo y del post-entrenamiento, no del tamaño. En tercer lugar, con los $\alpha$ más pequeños, la mayoría de las respuestas CoT correctas se escriben antes de realizar ningún razonamiento. En cuarto lugar, en $\alpha=0.05$ un conjunto aleatorio de tokens del mismo tamaño casi no produce respuestas correctas (Qwen3.5-2B y 9B), mientras que un conjunto de los tokens más frecuentes funciona tan bien o mejor que el conjunto de índices más bajos (2B y 9B; el tamaño de su ganancia en 9B GSM8K depende de 536 tokens siempre conservados), de modo que el suelo depende de qué tokens se conservan y no solo de cuántos. Extraemos las implicaciones para la evaluación de la poda de vocabulario: evaluar con cadena de pensamiento, comparar más de una forma de elegir los tokens conservados y comprobar las tasas de parada y de extracción de respuestas, no solo la precisión.}

\begin{document}
\maketitle

\section{Introduction}
Language models use large vocabularies of subword tokens, from about 128,000 tokens in Llama-3.1 to about 250,000 in Qwen3.5 and Gemma-4. Many methods make the model smaller or faster by using only part of this vocabulary at the output: trimming the vocabulary of a language model \citep{ushio2023trimming}, a smaller output head for the drafter in speculative decoding \citep{goel2025vocabtrim}, or restricting decoding to a sub-vocabulary that provably contains the top-k tokens \citep{liu2025csv}. They are judged on direct-answer or output-format metrics. Chain-of-Thought (CoT) prompting \citep{wei2022cot} instead elicits reasoning tokens from a model, with the final answer conditioned on this trace. Previous evaluations have not measured the cost of a smaller vocabulary on CoT. Pruning the drafter of speculative decoding changes the acceptance rate and thus the speed, but not the accuracy of the target model. Rather than introducing a new pruning method, we present a stress test of vocabulary constraints on CoT, with relevance for cases where pruning restricts the output of the model itself.

\begin{figure}[t]\centering\includegraphics[width=1.0\columnwidth]{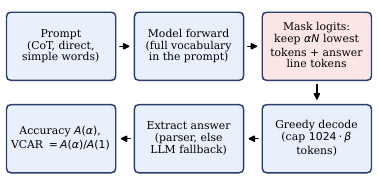}\caption{Method. The model sees the full vocabulary in the prompt; only decoding is restricted.}\label{fig:method}
\end{figure}

We ask how small the output vocabulary can be before CoT breaks, and whether direct answering breaks at the same point. We restrict only the decoding. The model reads the prompt with its full vocabulary, and at each step it can only choose among the $\alpha N$ lowest-index ordinary tokens of its vocabulary, plus the few tokens needed to write and end the answer line (Figure~\ref{fig:method}). The lowest-index tokens of a byte-pair-encoding vocabulary \citep{sennrich2016bpe} are the ones created first, so they are the primitive pieces (bytes, characters, short common strings), and the highest-index tokens are long words and word parts. A small $\alpha$ forces the model to spell with short pieces.

% NEW: consistency wording fix; numerical results unchanged.
We test 21 checkpoints from three families, including three Qwen generations, base and instruct. We add a direct-answer control in which models respond without CoT, a check that counts only parser-read answers, a failure census, an analysis of the kept tokens, and random and frequency kept sets of the same size. Our results are:
\begin{itemize}\setlength\itemsep{0pt}\setlength\parsep{0pt}
\item With lowest-index kept sets, CoT has a sharp degradation. On MMLU and ARC the median CoT retention is 0.54 at $\alpha=0.05$ and 0.17 at $\alpha=0.01$, while direct answers of instruct checkpoints stay at 1.00 down to $\alpha=0.001$ (Section~\ref{sec:head}).
\item The floor moves by a factor of 28 between checkpoints. The robustness of CoT to vocabulary constraints depends on model version and post-training, but we find no effect of parameter count (Section~\ref{sec:floor}).
\item At the lowest $\alpha$ most remaining correct answers are written before any reasoning, and the failed outputs mostly repeat until the cap (Section~\ref{sec:left}).
\item A random kept set of the same size collapses CoT (raw accuracy 0.02 and 0.00 on GSM8K and MMLU for Qwen3.5-2B, against 0.28 and 0.21 for the lowest-index set), while a set of frequent tokens does not (0.35 and 0.37). So the floor depends on which tokens are kept (Section~\ref{sec:rules}).
\end{itemize}

% NEW: consistency wording fix; numerical results unchanged.
Section~\ref{sec:pruning} turns these results into concrete checks for the evaluation of vocabulary pruning.

\section{Related Work}
We list the closest work and say how our setting differs.

\paragraph{Vocabulary compression of the text.} \citet{maxwell2025ldv} limits the output to a defining vocabulary of about 2,000 words and tests it on 20 sentences. We mask the token vocabulary of the model itself, sweep $\alpha$, and measure benchmark accuracy on 21 checkpoints.

\paragraph{Format restrictions.} \citet{tam2024speak} show that format restrictions (JSON, XML) lower reasoning accuracy. We do not restrict the format. We restrict which tokens exist, and we change the restriction in small steps.

\paragraph{Vocabulary pruning for speed.} VocabTrim \citep{goel2025vocabtrim} uses a trimmed output head for the drafter of speculative decoding, and CSV-Decode \citep{liu2025csv} uses certified sub-vocabularies with exactness guarantees. These methods keep the output of the target model the same, so only the speed changes. FR-Spec \citep{zhao2025frspec} also keeps the drafter to the most frequent tokens of an external corpus. Our lowest-index rule is a stress test, not a pruning method: we remove tokens on purpose and measure the damage. \citet{ushio2023trimming} delete the tokens that a target language does not need and report retained performance on four tasks. We cut by index, not by language, and we compare CoT with direct answers.

\paragraph{Constrained decoding, filler tokens and vocabulary size.} Lexically constrained decoding forces chosen words into the output \citep{hokamp2017gbs,post2018dba}; we do the opposite and allow only chosen tokens. \citet{pfau2024dots} show that meaningless filler tokens can replace a chain of thought on some tasks when the model is trained for it, so the content of the CoT tokens is not always needed. \citet{tao2024vocabscaling} study the best vocabulary size at training time; we change the usable vocabulary at inference time only.

\paragraph{Word reachability.} The word coverage score \citep{awad2026wcs} measures which words become unreachable under sampling filters. We set a hard vocabulary limit and measure task accuracy.

\paragraph{Tokenization and reasoning.} Tokenization changes how well models do arithmetic \citep{singh2024tokenization}, and subword vocabularies are one of many choices of text unit \citep{mielke2021words}. We do not change the tokenizer; we limit which of its tokens can be generated.

\section{Method}
\subsection{Restricted vocabulary}\label{sec:restricted}
Let $N$ be the number of ordinary tokens of a tokenizer, without special tokens and unused placeholders. For a fraction $\alpha\in(0,1]$ the model may generate the $\lfloor\alpha N\rfloor$ ordinary tokens with the lowest index. We set the logits of all other tokens to $-\infty$ at every decoding step, so the prompt is read with the full vocabulary. Special tokens are always kept and placeholder tokens are always blocked. The lowest-index rule adds only the answer-line tokens. The random and frequency sets also keep 536 basic tokens (single ASCII characters, whitespace tokens and the answer-line tokens) inside the budget; for Qwen3.5 at $\alpha=0.05$, 210 of them are among the lowest 12,402 ids and 326 are not (Appendix~\ref{app:gemmasize}). Lowest index is a proxy for ``primitive token'', because in byte-pair encoding, higher-indexed tokens are formed by progressively merging lower-index ones. We choose this approach because it is the extreme case of a heavily constrained vocabulary that has only short pieces: it asks whether reasoning can be written with spelling-level tokens alone. Section~\ref{sec:rules} compares it with random and frequency kept sets of the same size. We did not check this for every tokenizer, and we find that it does not hold for Gemma-4 (Section~\ref{sec:tok}).

The answer line (\texttt{Answer}, the colon, whitespace and the end-of-sequence token) is always allowed. For Gemma-4, whose token ids do not follow merge order, the single-character ASCII tokens are placed first inside the $\lfloor\alpha N\rfloor$ budget and the lowest-index tokens fill the rest, so every model family keeps the same number of ordinary tokens at a given $\alpha$ (Appendix~\ref{app:gemmasize}).

\subsection{Prompts and decoding}
We use two prompts. The CoT prompt asks the model to reason and to end with a line that starts with \texttt{Answer:}. The direct prompt asks for the answer without reasoning, and \texttt{Answer:} is already written at its end, while in CoT the model must generate it. Instruct checkpoints use their chat template, base checkpoints use a completion-style prompt, and thinking mode is off for all models. Decoding is greedy (temperature 0), with a generation cap of $1024\cdot\beta$ tokens. With fewer allowed tokens, the same text needs more tokens, because a given word might need to be spelled out with several lower-indexed tokens rather than by a single higher-indexed token. We measure this inflation $\beta$ as the number of tokens needed to write a reference text using only the allowed tokens, divided by the number needed with the full vocabulary, and we multiply the generation budget by $\beta$. For Qwen3.5, $\beta$ is 1.22 (MMLU) and 1.08 (GSM8K) at $\alpha=0.05$, and 4.6 and 2.3 at $\alpha=0.001$.

\subsection{Answer extraction}
A parser reads the \texttt{Answer:} line (strict). For direct multiple choice answers, we also accept a leading option letter or the text of one option. If the parser finds nothing, \texttt{gemini-3.5-flash} at temperature 0 reads the output and extracts an answer (LLM fallback; the judges of Appendix~\ref{app:judge} are other models). Outputs with no answer are scored as incorrect. 

\subsection{Metric}
$A(\alpha)$ is accuracy at $\alpha$. We define the vocabulary constrained accuracy ratio $\mathrm{VCAR}_\alpha=A(\alpha)/A(1)$, the ratio of the accuracy under the vocabulary constraint to the model's unconstrained accuracy. VCAR is a retention ratio, so it is not stable when $A(1)$ is close to chance, and we give the raw $A(1)$ in the Appendix. We summarize a curve by $\alpha_{50}$, the first $\alpha$ where the VCAR falls below 0.5, interpolated in $\log\alpha$.

\section{Experimental Setup}
\paragraph{Checkpoints.} We test 21 checkpoints: Qwen3.5 (2B, 9B, 27B, 35B-A3B; base for 2B, 9B and 35B-A3B) \citep{qwen2026qwen35}, Qwen3-14B \citep{yang2025qwen3} and Qwen2.5 (14B and 72B) \citep{qwen2024qwen25}, base and instruct, Llama-3.1-8B \citep{llama2024llama3}, base and instruct, and Gemma-4 (E2B, E4B, 12B), base and instruct \citep{gemma2026gemma4}. Qwen2.5-72B is run in int8. The ordinary-token counts $N$ are 248,044 (Qwen3.5), 151,643 (Qwen2.5 and Qwen3), 128,000 (Llama-3.1) and 255,893 (Gemma-4, after removing 6,227 unused placeholder entries).

\paragraph{Tasks.} We use the tinyBenchmarks \citep{polo2024tiny} versions of MMLU \citep{hendrycks2021mmlu}, ARC-Challenge \citep{clark2018arc} and GSM8K \citep{cobbe2021gsm8k}, 100 items per task, so every cell has 100 items. We checked that the gold answers in our files are, in the same order, the gold answers of the tinyBenchmarks items (all 100 items for MMLU and GSM8K; for ARC, two items use numeric labels in tinyBenchmarks and letters in our files, and they agree after mapping). We report plain accuracy over the 100 items, not the item-response-theory estimate of tinyBenchmarks.

\paragraph{Grid and runs.} $\alpha$ takes ten values: 1, 0.5, 0.25, 0.1, 0.05, 0.025, 0.01, 0.005, 0.0025 and 0.001. There is one greedy run per cell, so there are no seeds. Direct-answer cells exist for 16 checkpoints on MMLU and ARC. Five large checkpoints (Qwen3.5-27B, Qwen3.5-35B-A3B base and instruct, Qwen2.5-72B base and instruct) have none. GSM8K is used for CoT only, because the direct-answer accuracy is too low to use as a baseline (0.03 to 0.41 at $\alpha=1$ in the 16 checkpoints).

% NEW: consistency wording fix; numerical results unchanged.
\paragraph{Summary numbers.} The numbers are medians over model-task pairs: 16 checkpoints with direct cells and MMLU and ARC give 32 pairs. We use the median because VCAR curves of single 100-item cells are noisy. The confidence interval of a median comes from a two-level bootstrap: we resample the 16 checkpoints, then the 100 items of each selected pair (1000 draws).

\section{Results}
\subsection{CoT against direct answers}\label{sec:head}
\begin{figure}[t]\centering\includegraphics[width=0.70\columnwidth]{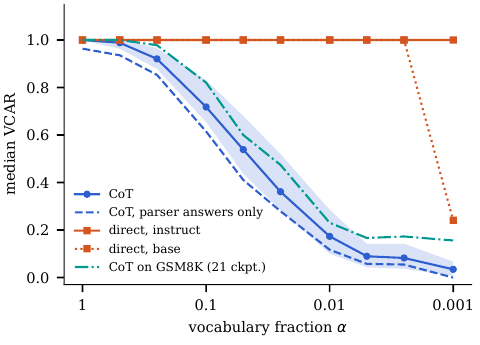}\caption{Median VCAR against $\alpha$ for 16 checkpoints with both prompts (MMLU and ARC, 32 model-task pairs), with the bootstrap interval of the CoT median. The GSM8K line is the median over all 21 checkpoints.}\label{fig:summary}
\end{figure}

% NEW: consistency wording fix; numerical results unchanged.
Figure~\ref{fig:summary} and Table~\ref{tab:head} give the main result. CoT retention falls early as the vocabulary shrinks. The median at $\alpha=0.05$ is 0.54 (95\% interval 0.44 to 0.68, from a bootstrap over the 16 checkpoints and then over the items; all checkpoints share the same 100 items per task) and at $\alpha=0.01$ it is 0.17 (0.10 to 0.29). Table~\ref{tab:head} gives the other values. The spread between checkpoints is large. Direct answers of the 8 instruct checkpoints maintain a median VCAR of 1.00 at every $\alpha$ down to 0.001. Direct answers of base checkpoints maintain VCAR=1.00 down to $\alpha=0.0025$, with a sharp drop from 0.0025 to 0.001; in the outputs of two of them, Llama-3.1-8B writes nothing and Qwen2.5-14B writes a number instead of a letter.

This contrast needs to be interpreted with care. A multiple-choice direct answer needs one letter, and the letters and digits are among the first tokens of the vocabulary (in Qwen2.5, Qwen3.5 and Llama-3.1 the letters A to D have IDs 32 to 35 and the digits 0-9 have IDs 15 to 24; in Gemma-4 they are kept through the ASCII rule). So the direct control shows that the decision between the options is still available through a very small vocabulary. It does not show that the model could explain how it arrived at the answer. We ran two controls on Qwen3.5-2B and 9B, MMLU, lowest-index kept sets (100 items, one run each). If the model must write the text of the correct option and not a letter, accuracy falls from 0.58 (2B; 9B: 0.75) at $\alpha=1$ to 0.33 (9B: 0.45) at 0.05 (33\% of the 2B outputs without an answer) and 0.41 (9B: 0.51) at 0.01, while the letter answer stays at 0.57 (9B: 0.74) at all three. If the tokens A to D are removed from the kept set, the letter answer falls to 0.05, 0.05 and 0.04 (9B: 0.00 at all three, no answer parsed), so the letter control can fail and depends on these tokens. The same tokens are also word-initial pieces, so this control also hurts text answers (0.01, 0.02, 0.06 for 2B; 0.27, 0.13, 0.07 for 9B); we use it only as a check of the letter control. Only two checkpoints of one family were tested. What breaks under restriction is the written reasoning, not access to the answer. The control is therefore a lower bound on how well direct answering survives, and a direct answer is also scored more leniently (a letter or the text of an option) than the strict \texttt{Answer:} line of CoT.

\begin{table}[t]\centering\small\setlength{\tabcolsep}{3.5pt}
\shrinkbox{\columnwidth}{\begin{tabular}{rcccccc}\hline
$\alpha$ & CoT full & CoT strict & Direct & Direct & LLM & answer \\
 & median [95\% CI] & parser only & instr. & base & extr. & first \\\hline
1 & 1.00 [1.00, 1.00] & 0.96 & 1.00 & 1.00 & 8\% & 0\% \\
0.1 & 0.72 [0.65, 0.83] & 0.61 & 1.00 & 1.00 & 14\% & 1\% \\
0.05 & 0.54 [0.44, 0.68] & 0.41 & 1.00 & 1.00 & 17\% & 1\% \\
0.025 & 0.36 [0.28, 0.52] & 0.28 & 1.00 & 1.00 & 20\% & 2\% \\
0.01 & 0.17 [0.10, 0.29] & 0.12 & 1.00 & 1.00 & 17\% & 15\% \\
0.0025 & 0.08 [0.04, 0.14] & 0.05 & 1.00 & 1.00 & 32\% & 51\% \\
0.001 & 0.03 [0.01, 0.07] & 0.00 & 1.00 & 0.24 & 36\% & 76\% \\
\hline\end{tabular}}
\caption{Medians over 16 checkpoints with direct-answer cells and MMLU, ARC (32 model-task pairs): CoT retention VCAR with the LLM fallback (full), CoT retention counting only answers read by the deterministic parser (divided by the full $A(1)$), and direct-answer retention for the 8 instruct and 8 base checkpoints. The last two columns are shares of the correct CoT answers of all 21 checkpoints on MMLU and ARC that were extracted by the LLM fallback, and that are answer-first (the output has \texttt{Answer} in its first 40 characters, or at most 30 generated tokens). CI: two-level bootstrap (1000 draws): we resample the 16 checkpoints, then the 100 items of each selected pair.}\label{tab:head}
\end{table}

% NEW: consistency wording fix; numerical results unchanged.
On GSM8K the CoT median falls more slowly: 0.60 at $\alpha=0.05$, 0.23 at 0.01 and 0.16 at 0.001. The advantage over MMLU and ARC is modest. It is 0.09 at $\alpha=0.05$, 95\% interval 0.06 to 0.12 over checkpoints; GSM8K is higher in 18 of 21 checkpoints. At $\alpha=0.05$ degradation comes from fewer outputs that run until the generation cap (73\% of GSM8K outputs stop before the cap, against 52\% for MMLU and ARC), not from higher accuracy among the outputs that stop (0.84 on GSM8K, 0.75 on MMLU and 0.88 on ARC). GSM8K text is more mathematical and uses fewer distinct words, but this does not separate correct from wrong outputs inside the task (Appendix~\ref{app:gsm}). So GSM8K does not reason better on the small vocabulary; its outputs more often terminate before the cap. The math format and the numeric answer are confounded with the task, and we did not test them separately.

\begin{figure*}[t]\centering\includegraphics[width=0.78\textwidth]{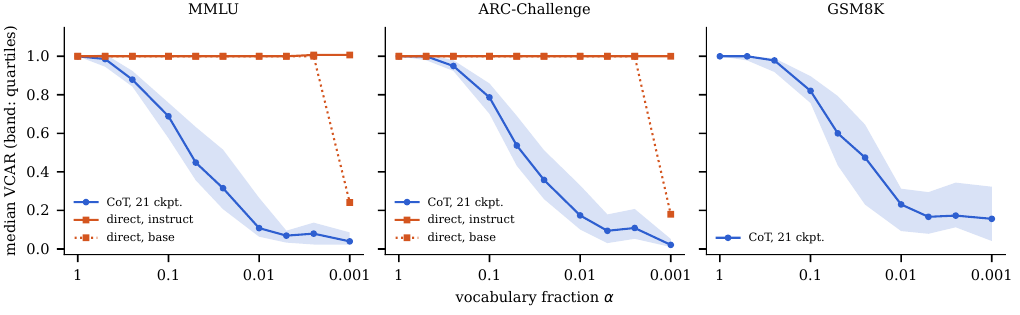}\caption{Median VCAR against $\alpha$ for each task. CoT: all 21 checkpoints, band is the interquartile range. Direct answers: instruct and base checkpoints with direct cells (no GSM8K).}\label{fig:pertask}
\end{figure*}

Figure~\ref{fig:pertask} shows the three tasks separately. The median CoT retention at $\alpha=0.05$ is 0.45 on MMLU, 0.54 on ARC and 0.60 on GSM8K, and at $\alpha=0.01$ it is 0.11, 0.17 and 0.23 (all 21 checkpoints). The order of the tasks is the same at every $\alpha$ between 0.1 and 0.01, so the floor does not depend on one task.

\subsection{Where the floor is}\label{sec:floor}
\begin{figure*}[t]\centering\includegraphics[width=0.78\textwidth]{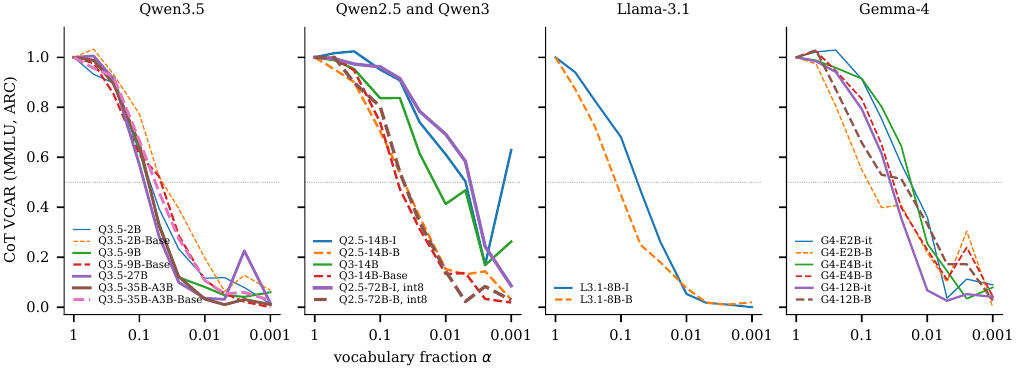}\caption{CoT VCAR (mean of MMLU and ARC) against $\alpha$ for all 21 checkpoints, by tokenizer family. Solid: instruct; dashed: base; thicker lines are larger models. Dotted horizontal line: VCAR 0.5.}\label{fig:family}
\end{figure*}

\begin{figure}[t]\centering\includegraphics[width=1.0\columnwidth]{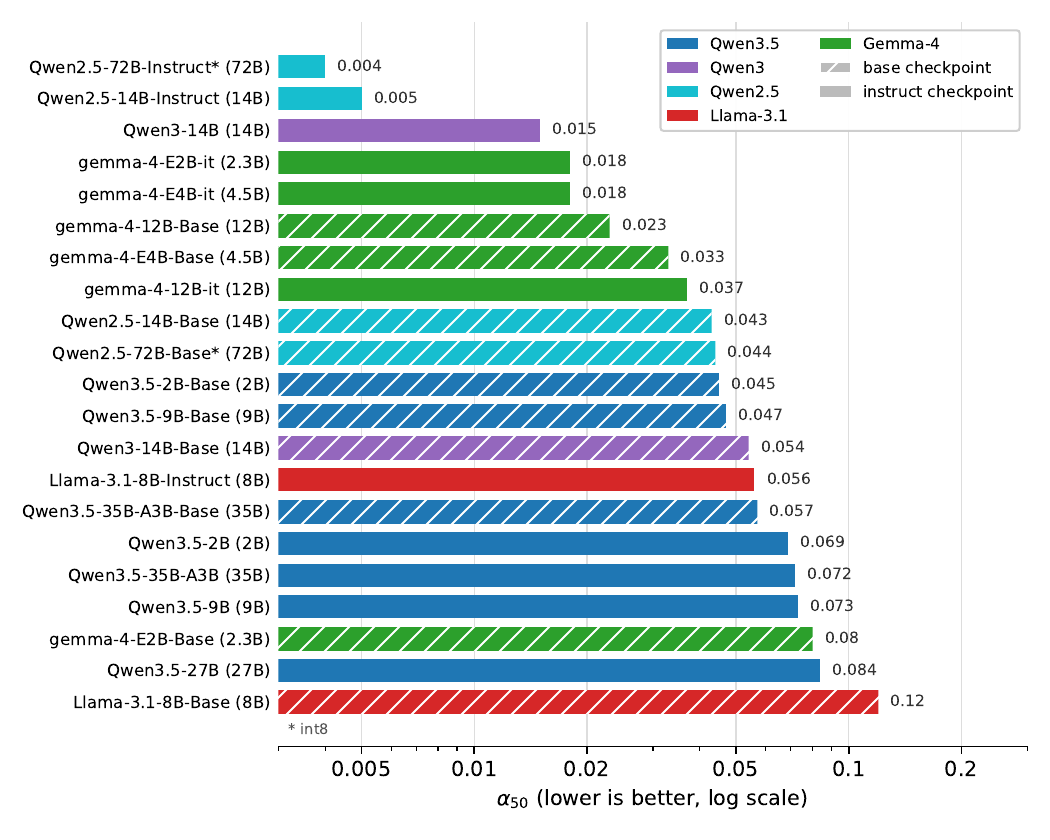}\caption{$\alpha_{50}$ for the 21 checkpoints, sorted from most to least robust (log scale; lower is better). Color indicates model family; solid bars are instruct checkpoints and hatched bars are base checkpoints. * int8.}\label{fig:a50}
\end{figure}

Figure~\ref{fig:family} shows every checkpoint and Figure~\ref{fig:a50} shows $\alpha_{50}$ (Table~\ref{tab:arms}). The median hides a large spread. $\alpha_{50}$ goes from 0.004 (Qwen2.5-72B-Instruct) to 0.12 (Llama-3.1-8B base), a factor of 28. Three patterns stand out.

\begin{table*}[t]\centering\footnotesize\setlength{\tabcolsep}{2.2pt}
\shrinkbox{\textwidth}{\begin{tabular}{lrcccccccccc}\hline
Checkpoint & B & $\alpha_{50}$ & \multicolumn{3}{c}{CoT $A(1)$} & \multicolumn{3}{c}{CoT VCAR, MMLU/ARC} & GSM8K & Direct \\
 & params & & MMLU & ARC & GSM8K & $\alpha$=.05 & .01 & .001 & VCAR .05 & VCAR .001 \\\hline
Qwen3.5-2B & 2 & 0.069 & 0.63 & 0.89 & 0.89 & 0.39 & 0.12 & 0.01 & 0.37 & 1.00 \\
Qwen3.5-2B-Base & 2 & 0.045 & 0.61 & 0.85 & 0.80 & 0.52 & 0.20 & 0.07 & 0.60 & 0.01 \\
Qwen3.5-9B & 9 & 0.073 & 0.82 & 0.99 & 0.96 & 0.34 & 0.08 & 0.06 & 0.39 & 1.00 \\
Qwen3.5-9B-Base & 9 & 0.047 & 0.87 & 0.97 & 0.96 & 0.52 & 0.11 & 0.00 & 0.70 & 0.85 \\
Qwen3.5-27B & 27 & 0.084 & 0.91 & 0.99 & 0.96 & 0.28 & 0.04 & 0.02 & 0.42 & -- \\
Qwen3.5-35B-A3B & 35 & 0.072 & 0.89 & 0.97 & 0.99 & 0.33 & 0.03 & 0.01 & 0.41 & -- \\
Qwen3.5-35B-A3B-Base & 35 & 0.057 & 0.89 & 0.99 & 0.92 & 0.46 & 0.11 & 0.03 & 0.79 & -- \\
Qwen2.5-14B-Instruct & 14 & 0.005 & 0.80 & 0.95 & 0.95 & 0.91 & 0.61 & 0.63 & 0.97 & 1.00 \\
Qwen2.5-14B-Base & 14 & 0.043 & 0.74 & 0.95 & 0.92 & 0.54 & 0.15 & 0.03 & 0.66 & 0.11 \\
Qwen3-14B & 14 & 0.015 & 0.82 & 0.97 & 0.96 & 0.84 & 0.41 & 0.26 & 0.80 & 1.01 \\
Qwen3-14B-Base & 14 & 0.054 & 0.74 & 0.95 & 0.96 & 0.47 & 0.13 & 0.02 & 0.57 & 0.03 \\
Qwen2.5-72B-Instruct (int8) & 72 & 0.004 & 0.91 & 0.98 & 0.96 & 0.92 & 0.69 & 0.09 & 0.96 & -- \\
Qwen2.5-72B-Base (int8) & 72 & 0.044 & 0.87 & 0.92 & 0.93 & 0.54 & 0.14 & 0.03 & 0.67 & -- \\
Llama-3.1-8B-Instruct & 8 & 0.056 & 0.80 & 0.89 & 0.87 & 0.47 & 0.05 & 0.00 & 0.55 & 1.00 \\
Llama-3.1-8B-Base & 8 & 0.12 & 0.51 & 0.54 & 0.49 & 0.25 & 0.08 & 0.02 & 0.37 & 0.00 \\
gemma-4-E2B-it & 2.3 & 0.018 & 0.70 & 0.86 & 0.93 & 0.75 & 0.36 & 0.09 & 0.85 & 1.04 \\
gemma-4-E2B-Base & 2.3 & 0.08 & 0.38 & 0.40 & 0.30 & 0.40 & 0.22 & 0.00 & 0.43 & 0.32 \\
gemma-4-E4B-it & 4.5 & 0.018 & 0.84 & 0.97 & 0.95 & 0.80 & 0.25 & 0.08 & 0.91 & 1.02 \\
gemma-4-E4B-Base & 4.5 & 0.033 & 0.49 & 0.67 & 0.52 & 0.65 & 0.23 & 0.04 & 0.58 & 1.15 \\
gemma-4-12B-it & 12 & 0.037 & 0.92 & 0.98 & 0.97 & 0.62 & 0.07 & 0.04 & 0.73 & 1.02 \\
gemma-4-12B-Base & 12 & 0.023 & 0.66 & 0.82 & 0.78 & 0.53 & 0.33 & 0.03 & 0.59 & 0.79 \\
\hline\end{tabular}}
\caption{All 21 checkpoints. $\alpha_{50}$: first $\alpha$ where the mean of the MMLU and ARC VCAR falls below 0.5 (interpolated in $\log\alpha$). Params in billions (effective for Gemma-4 E-series; the 72B models are int8). Names follow Hugging Face; base checkpoints end in -Base. Direct: mean of MMLU and ARC direct-answer VCAR at $\alpha=0.001$ (-- if no direct cells). Interpolated $\alpha_{50}$ is a summary of 100-item curves; read at two digits at most.}\label{tab:arms}
\end{table*}

\paragraph{No size effect.} The four Qwen3.5 instruct checkpoints, from 2B to 35B-A3B, have $\alpha_{50}$ between 0.069 and 0.084, with no trend. In Qwen2.5-Instruct the 72B model is at 0.004 and the 14B model at 0.005. Size does not move the floor in our data, but this rests on one MoE family and one int8 model, and Llama has one size.

\paragraph{Generation matters.} The Qwen instruct checkpoints are ordered by release: Qwen2.5 at $\alpha_{50}\approx0.005$, Qwen3 at 0.015 and Qwen3.5 at 0.07. The newer model needs a larger vocabulary. We do not know the cause. Release date is confounded with the post-training recipe and with the tokenizer (about 152,000 ordinary tokens in Qwen2.5 and Qwen3, 248,000 in Qwen3.5), and we did not separate them.

\paragraph{Post-training moves the floor in both directions.} Qwen2.5 instruct is 9 to 10 times lower than its base model (0.005 and 0.004 against 0.043 and 0.044), and Qwen3-14B instruct is 3.6 times lower (0.015 against 0.054). Llama-3.1 instruct is lower than base (0.056 against 0.12) and the Gemma-4 E-series instruct are lower (0.018 against 0.080 and 0.033), but Qwen3.5 instruct is higher than its base (0.069, 0.073 and 0.072 against 0.045, 0.047 and 0.057), and Gemma-4-12B instruct is higher (0.037 against 0.023). In each of these minimal comparisons, models are matched on tokenizer and parameter count, isolating post-training as an influence on performance under vocabulary constraints, albeit without a consistent direction.

\subsection{What is left at the lowest $\alpha$}\label{sec:left}
At $\alpha=0.001$ the kept set has 134 (Llama-3.1) to 261 (Gemma-4) tokens. Table~\ref{tab:census} in Appendix~\ref{app:census} shows what the outputs look like. At $\alpha=0.01$, 78\% to 90\% of the outputs of the Qwen3.5, Llama-3.1 and Gemma-4 instruct groups have no extractable answer and 81\% to 92\% reach the generation cap, and at $\alpha=0.001$ these are 90\% to 99\% and 86\% to 100\%. Much of this is repeated text: at $\alpha=0.001$, 57\% to 100\% of the outputs have more than half of their 8-grams repeated. The Qwen2.5 and Qwen3 instruct group fails less (41\% without answer at $\alpha=0.01$, 63\% at 0.001). Base checkpoints look like the instruct ones.

In the CoT condition, correct answers at the lowest $\alpha$ are not the same kind of answers as at $\alpha=1$. We call an output answer-first if \texttt{Answer} is in its first 40 characters or it has at most 30 generated tokens. For MMLU and ARC, 1\% of the correct CoT answers are answer-first at $\alpha=0.1$ and 15\% at $\alpha=0.01$, but 51\% at $\alpha=0.0025$ and 76\% at $\alpha=0.001$ (last column of Table~\ref{tab:head}; 267 correct answers at $\alpha=0.001$). A typical correct output of Qwen2.5-14B-Instruct at $\alpha=0.001$ starts with \texttt{Answer: C} and then repeats text until the cap (Appendix~\ref{app:census}). The model skips the reasoning and answers directly, which it can do because the letters are in the kept set. So the small rebound of the CoT curve of some checkpoints at $\alpha\leq0.005$ (Figure~\ref{fig:family}) is not reasoning that survived. It is the direct answer coming back. This is concentrated: Qwen2.5-14B-Instruct and Qwen3-14B give 159 of the 267 correct answers at $\alpha=0.001$. On GSM8K, 38\% of the correct answers at $\alpha=0.001$ are answer-first.

\subsection{Robustness checks}\label{sec:robust}
\paragraph{Parser answers only.} The LLM fallback reads the outputs that the parser cannot read, so it could rescue wrong-looking text. Of the correct CoT answers on MMLU and ARC, 8\% come from the fallback at $\alpha=1$, 17\% at $\alpha=0.05$ and 0.01, and 36\% at 0.001 (Table~\ref{tab:head}). If we count only answers read by the parser and divide by the full $A(1)$, the median retention is 0.61 at $\alpha=0.1$, 0.41 at 0.05, 0.12 at 0.01 and 0.00 at 0.001. The parser-only floor is a little lower (0.41 against 0.54 at $\alpha=0.05$, 0.12 against 0.17 at 0.01), and the shape and the contrast with direct answers stay. Dividing by the parser-only $A(1)$ instead gives 0.69, 0.48 and 0.17.

\paragraph{Without Gemma-4.} Gemma-4 keeps the ASCII characters inside its budget (Section~\ref{sec:restricted}). It is 6 of the 21 checkpoints and 6 of the 16 with direct cells, and it keeps more CoT accuracy than the others (see Table~\ref{tab:gemma} in Appendix~\ref{app:gemma}). Without it the median CoT retention on MMLU and ARC is 0.49 at $\alpha=0.05$ and 0.11 at 0.01, against 0.54 and 0.17, so the floor is a little lower and the direct-answer contrast does not change.
% NEW: consistency wording fix; numerical results unchanged.
\paragraph{Quality of the text.} Retention could be high because the CoT is still sound, or because the extractor finds an answer in broken text. Two LLM judges (Gemini 2.5 Flash and GPT-5 mini; 3,300 outputs of 11 instruct checkpoints, 20 items per task; Appendix~\ref{app:judge}) rate each output on three yes or no questions: severe repetition, coherent reasoning, and whether the reasoning supports the extracted answer. They agree well (Cohen's kappa 0.93, 0.84 and 0.84; exact agreement 96\%, 92\% and 92\%, 3,299 outputs rated by both). Over the two judges, severe repetition goes from 17 to 19\% of the outputs at $\alpha=0.1$ to 32 to 37\% at 0.05, 74 to 75\% at 0.01 and 84 to 87\% at 0.001. Coherent reasoning falls from 78 to 86\% at $\alpha=0.1$ to 58 to 70\% at 0.05, 15 to 26\% at 0.01 and 1 to 3\% at 0.001, and support for the answer follows it (76 to 82\%, 56 to 66\%, 15 to 24\% and 3\%; Appendix~\ref{app:judge}). The judges did not see the question, so they are only indicative. Two checks without a model (repeated 4-grams and non-words) also measure text degradation (Appendix~\ref{app:judge}); repeated 4-grams increase before dropping at $\alpha=0.001$. We also read 100 random fallback outputs at $\alpha\leq0.05$ ourselves (one reader who knew the gold answer, not blind, first and last 150 to 300 characters only; exploratory): the text states the extracted answer in 56 (95\% interval 46 to 66\%), 80\% on GSM8K but 39\% on MMLU and ARC (23 of 59, 27 to 53\%). So fallback answers on multiple choice are often not supported by the text.

% NEW: consistency wording fix; numerical results unchanged.
\paragraph{Prompt that asks for simple words.} A CoT prompt that asks for only simple, common words, tried on Qwen3.5-2B, Qwen3.5-9B and Gemma-4-E4B (instruct; MMLU and GSM8K; Appendix~\ref{app:simple}), raises accuracy at $\alpha=0.05$ in all six cells, with confidence intervals excluding zero in four (for Qwen3.5-9B on GSM8K from 0.37 to 0.77, interval of the difference 0.28 to 0.52). The gain is mostly a stopping effect: 64\% to 94\% of the outputs stop before the cap (20\% to 89\% with plain CoT), and accuracy among the outputs that stop is not higher in three of the six cells (see Table~\ref{tab:simple2} in Appendix~\ref{app:simple}). At $\alpha=0.001$ only Gemma-4-E4B gains (0.10 to 0.42 on MMLU), with outputs that spell words with separators between letters; Gemma-4 keeps all ASCII tokens, so this is not comparable with the other families. We did not run the prompt on the other 18 checkpoints.

\subsection{Other kept sets}\label{sec:rules}
All results above use the lowest-index rule. At $\alpha=0.05$ we compare it with a random kept set of the same size (one random draw) and with a frequency set made of the most frequent tokens of a neutral corpus (English Wikipedia, 364 articles, no benchmark text), as FR-Spec builds its drafter vocabulary from an external corpus \citep{zhao2025frspec}. Table~\ref{tab:rules} gives CoT accuracy for Qwen3.5-2B and 9B, 100 items, one run per cell. The random set collapses: it gives 0.02 on GSM8K and 0.00 on MMLU for 2B and 0.01 and 0.01 for 9B, against 0.28 and 0.21 (2B) and 0.37 and 0.23 (9B) for the lowest-index set. The paired differences are $-0.26$ and $-0.21$ for 2B and $-0.36$ and $-0.22$ for 9B, and all four intervals exclude zero. A larger cap does not change this, and the frequency set gives the same numbers with its own cap (Appendix~\ref{app:rules}). The frequency set does at least as well as the lowest-index set: it gives 0.35 and 0.37 (2B) and 0.65 and 0.50 (9B), with differences of $+0.07$ and $+0.16$ (2B) and $+0.28$ and $+0.27$ (9B); three of the four intervals exclude zero. The frequency set mainly helps the model to end with an answer: its parse rate is 0.52 and 0.71 (2B) and 0.67 and 0.60 (9B), against 0.43 and 0.39 (2B) and 0.41 and 0.33 (9B). On the items that both rules parse, the frequency set is never worse ($+0.04$ to $+0.13$), but no interval excludes zero, so better answer quality is a trend that we do not show (see Table~\ref{tab:matched} in Appendix~\ref{app:rules}). We also cut the 536 always-kept tokens of these two sets to 25 (format tokens, digits, letters A to D), with the same budget (see Table~\ref{tab:mincrit} in Appendix~\ref{app:rules}). On GSM8K the random set still fails (0.01 and 0.00): 70 and 59 of 100 outputs are now parsed, and only 1 and 0 are correct. On MMLU it gives 0.14 and 0.06 with 72 and 92 outputs still unparsed, so there format and stopping are not separated. The frequency gain on 9B GSM8K falls from 0.65 to 0.39 (difference $-0.26$ [$-0.37$, $-0.14$]; lowest-index 0.29), and its other three cells change by at most 0.06 with intervals that include zero. So the frequency set does at least as well as lowest-index, but its 9B GSM8K gain depends on the always-kept tokens. So the floor of Section~\ref{sec:floor} is not a property of vocabulary size alone. A random set of the same size breaks CoT and a frequent set does not, and the lowest-index set preserves far more CoT accuracy than a random set of the same size. These are one draw, one run and 100 items per cell, and other families are not tested.

\begin{table}[t]\centering\footnotesize\setlength{\tabcolsep}{2.5pt}
\shrinkbox{\columnwidth}{\begin{tabular}{lccccc}\hline
$\alpha=0.05$ & Lowest & Random & Freq. & Random $-$ lowest & Freq. $-$ lowest \\
 & index & & & [95\% interval] & [95\% interval] \\\hline
2B GSM8K & 0.28 & 0.02 & 0.35 & $-.26$ [$-.36,-.17$] & $+.07$ [$-.04,.18$] \\
2B MMLU & 0.21 & 0.00 & 0.37 & $-.21$ [$-.29,-.13$] & $+.16$ [$.05,.27$] \\
9B GSM8K & 0.37 & 0.01 & 0.65 & $-.36$ [$-.46,-.26$] & $+.28$ [$.16,.40$] \\
9B MMLU & 0.23 & 0.01 & 0.50 & $-.22$ [$-.31,-.13$] & $+.27$ [$.15,.39$] \\
\hline\end{tabular}}
\caption{CoT accuracy (raw, no LLM fallback) with three kinds of kept set of the same size, Qwen3.5-2B and 9B, $\alpha=0.05$, 100 items, one run and one random draw per cell. Intervals: paired bootstrap over the items. Details are in Appendix~\ref{app:rules}.}\label{tab:rules}

\end{table}

\section{Analysis: What Is Left in the Token Vocabulary}\label{sec:tok}
% NEW: consistency wording fix; numerical results unchanged.
We measured the kept sets of the four tokenizers with a word list of the 1000 most frequent English words (see Figure~\ref{fig:tokens} in Appendix~\ref{app:tokensfig}).

The kept sets get short quickly. At $\alpha=0.001$ the mean token length is 1.04 to 1.08 bytes for Qwen3.5, Qwen2.5 and Llama-3.1, so the model writes with single characters and bytes. The share of kept tokens that are standalone English words peaks at 33 to 36\% around $\alpha=0.25$ to 0.05 and is below 1\% at $\alpha=0.001$ (0.28\% to 0.75\%). Of the 1000 most frequent English words, 993 are one token in Qwen and Llama and all 1000 in Gemma-4. Their median rank is 3,609 (Qwen3.5), 3,736 (Qwen2.5), 3,821 (Llama-3.1) and 3,474 (Gemma-4), which is 1.4\% to 3.0\% of $N$, and the 90th percentile of the rank is 3.2\% to 6.6\% of $N$.

This does not explain the floor. For Qwen3.5-Instruct, $\alpha_{50}$ is 0.07 to 0.08, above the 3.2\% of $N$ where 90\% of the common words are still available, but CoT is already at 0.5 VCAR. For Qwen2.5-Instruct, $\alpha_{50}$ is 0.004 to 0.005, below the 2.5\% of $N$ that covers half of the common words, and CoT still works. The share of the tokens of its own unrestricted CoT output that a model can still write (17 checkpoints with this measurement) falls from 0.78--0.89 at $\alpha=0.05$ to 0.17--0.43 at $\alpha=0.001$, and it is a better candidate. It has a weak rank correlation with CoT VCAR between checkpoints at a fixed $\alpha$ ($\rho=0.21$ at $\alpha=0.05$, 0.45 at 0.025, 0.31 at 0.01, $n=17$). It is high when all points are pooled over $\alpha$ ($\rho=0.74$, 68 points), but only because both quantities fall with $\alpha$. So we find no evidence that word coverage or own-output coverage explains which checkpoints break first (with $n=17$ the correlations cannot be told from zero). The differences in Section~\ref{sec:floor} remain unexplained.

One more result concerns the construction. Gemma-4 is the only tokenizer here where rank is not the merge order: its mean kept-token length goes up at the end (6.4 bytes at $\alpha=0.001$) while the others go down to about 1 byte. For Gemma-4 the rule with the protected ASCII tokens does not keep primitive tokens, so its results should be read with this in mind.

\section{What This Means for Vocabulary Pruning}\label{sec:pruning}
% NEW: consistency wording fix; numerical results unchanged.
Our lowest-index rule is not a pruning method, so this is a statement about the pruning rule. Still, the numbers give a scale. At $\alpha=0.25$ the median CoT retention with the lowest-index set is 0.92, at $\alpha=0.1$ it is 0.72, with a range from 0.41 to 0.99 between checkpoints and tasks. So removing 75\% of the vocabulary by index already costs part of the CoT accuracy in the median, and it costs a lot for some checkpoints, while direct answers lose nothing. A method that is tested only with direct answers can look safe at a vocabulary size where CoT is not.

% NEW: consistency wording fix; numerical results unchanged.
The vocabulary-reduction methods we cite are not evaluated on chain of thought. FR-Spec \citep{zhao2025frspec} and CSV-Decode \citep{liu2025csv} keep the target output identical, so they are evaluated on speed. VocabTrim \citep{goel2025vocabtrim} trims the drafter head only. \citet{ushio2023trimming} test four direct-answer tasks. These evaluations can look safe where chain of thought is already hurt.

% NEW: consistency wording fix; numerical results unchanged.
Our kept sets map to these methods only loosely. The frequency set is the closest to FR-Spec. The lowest-index set is a worst case that no method would use, so we read its costs as stress-test bounds and not as predictions. The random set is a control. CSV-Decode and VocabTrim keep the target model unchanged, and \citet{ushio2023trimming} trim by language, so none of our sets maps to them and our numbers do not apply.

% NEW: consistency wording fix; numerical results unchanged.
For methods that restrict the output vocabulary of the model itself, our results suggest three checks. First, evaluate on chain of thought and not only on direct answers, because direct answers survive vocabularies where chain of thought is already broken. Second, report more than one kept-set construction, because at the same size a random set collapses chain of thought and a frequency set does not. Third, report stopping and parse rates next to accuracy, because the frequency-set gain is mostly a stopping effect that accuracy alone can hide.

% NEW: consistency wording fix; numerical results unchanged.
Weight pruning is a different literature, where chain-of-thought-aware evaluation exists: \citet{lucas2026rac} show that standard weight pruning loses more on reasoning than on language modeling, and chain-of-thought reconstruction keeps most of the reasoning accuracy. Our claims are about the output vocabulary only.

\section{Conclusion}
% NEW: consistency wording fix; numerical results unchanged.
Evaluations of vocabulary pruning that use direct answers miss the cost to chain of thought. CoT is not free under vocabulary pruning. With lowest-index kept sets, the median model-task pair keeps 0.72 of its CoT accuracy with 10\% of the vocabulary and 0.54 with 5\%, and loses most of it at 1\% (0.17), while the direct letter answers of instruct checkpoints are unaffected down to $\alpha=0.001$. The floor moves by a factor of 28 between checkpoints and follows model generation and post-training, not size, and it depends on which tokens are kept: a random set of the same size collapses CoT on Qwen3.5-2B and 9B, while the lowest-index set and a frequency set do not, and the 9B GSM8K frequency gain depends on the always-kept tokens (0.65 with 536, 0.39 with 25). At the smallest vocabularies, most remaining correct answers are written before any reasoning, and the frequency set mainly helps the model to stop with an answer. Our rule is a stress test, not a pruning method, and pruning that restricts the output of the model should be tested with CoT and more than one kept set. Our limits are one run and 100 items per cell, and, for the kept sets, two checkpoints of one family, one random draw and a single-run 9B baseline.

\section*{Limitations}
\begin{enumerate}\setlength\itemsep{0pt}\setlength\parsep{0pt}
\item We use tinyBenchmarks only, 100 items per cell: differences of a few points are not resolved, single subjects cannot be analyzed, and we report plain accuracy, not the item-response-theory estimate.
\item Size, generation and post-training are compared across released checkpoints without retraining, so the claims on what moves the floor are associations; Qwen2.5-72B is int8 while every other checkpoint is bf16.
\item Part of the correct CoT answers are read by an LLM fallback (17\% at $\alpha=0.05$ and 0.01, 36\% at 0.001); we report parser-only retention next to it. In our read of 100 fallback outputs (one reader who knew the gold answer, not blind) the text states the extracted answer in 56 (95\% interval 46 to 66\%), and in only 23 of 59 on MMLU and ARC. The two judges did not see the question; there is no blind human check.
\item The lowest-index rule is a proxy for primitive tokens; it follows merge order in Qwen and Llama but not in Gemma-4. Kept sets are compared on two checkpoints of one family, one random draw and one run; the 9B lowest-index baseline is a single run and the frequency set uses one corpus and its own generation cap.
\item The direct-answer control is easy (the answer letters are early token ids, so it is a lower bound with no variance) and is scored more leniently than CoT. The text-answer and letters-removed controls were run on Qwen3.5-2B and 9B only; five large checkpoints have no direct cells.
\item The lowest-index rule does not reserve the 536 always-kept tokens inside its budget, while the random and frequency sets do; the 9B GSM8K frequency gain depends on these tokens (Appendix~\ref{app:rules}). On MMLU the random failure is not separated from format and stopping. Each cell is one greedy run, without seeds, and the generation cap depends on $\beta$.
\item Only English benchmarks and the question types of MMLU, ARC and GSM8K are tested; we make no claim on code, long outputs, other languages, or reasoning-distilled models.
\item The tokenizer analysis uses the 1000 most frequent English words of the \texttt{wordfreq} package (alphabetic entries only). The exact prompts are given in Appendix~\ref{app:simple}.
\end{enumerate}

\section{Acknowledgements}
% Removed for double blind review
This work was supported by the Agencia Estatal de Investigación (AEI) (doi:10.13039/501100011033) under Grant ANNA (PID2025-169490OB-C21), by TUCAN6-CM (TEC-2024/COM460) funded by CM (ORDEN 5696/2024) and by European Union’s Horizon Europe research and innovation programme under project BRIDGE-AI (Grant 101299050). Gemini models access was provided by the Google Cloud Research Credits program for the Gemini Academic Program, and the open-weight models were deployed in the IPTC cluster and on GPUs donated by NVIDIA.

\bibliography{lfc}

\appendix
\section{Prompts}\label{app:simple}
The user message is the question (for MMLU and ARC with the options \texttt{A.} to \texttt{D.} on separate lines; for GSM8K the problem text), a blank line and the instruction. Instruct checkpoints get it as one user message through their chat template with thinking off; the GSM8K form says \texttt{<number>} for \texttt{<letter>} and ``a single number''.
\begin{itemize}\setlength\itemsep{0pt}\setlength\parsep{0pt}
\item CoT: \texttt{Think step by step, then give your final answer on a new line in exactly this format:} \texttt{Answer: <letter>}
\item Direct: \texttt{Answer with a single letter and nothing else.} \texttt{Answer:}
\item Simple words: \texttt{Think step by step using only simple, common words, then give your final answer on a new line in exactly this format:} \texttt{Answer: <letter>}
\end{itemize}
Base checkpoints receive the same text without a chat template: \texttt{Question:}, the question, a blank line and the instruction, and in the CoT condition also \texttt{Answer: Let's think step by step.} Generation stops at the end-of-sequence token, at a new \texttt{Question:} line, or at three consecutive line breaks. The direct prompt has a generation cap of 24 tokens.

\subsection*{Prompt that asks for simple words}
The simple-words prompt is the CoT prompt with ``using only simple, common words'' added after ``Think step by step''. We ran it on three instruct checkpoints, MMLU and GSM8K, at $\alpha\in\{1,0.1,0.05,0.001\}$, one greedy run of 100 items per cell; Tables~\ref{tab:simple} and~\ref{tab:simple2} give the accuracy and, at $\alpha=0.05$, the paired difference and the stopping rates. This is a small test; the three checkpoints were chosen for availability, not by a rule.

\begin{table}[!htbp]\centering\footnotesize\setlength{\tabcolsep}{2.5pt}
\shrinkbox{\columnwidth}{\begin{tabular}{llcccc}\hline
model & task & $\alpha=1$ & 0.1 & 0.05 & 0.001 \\\hline
Qwen3.5-2B & MMLU & 0.63/0.56 & 0.34/0.47 & 0.20/0.45 & 0.01/0.02 \\
Qwen3.5-2B & GSM8K & 0.89/0.77 & 0.61/0.57 & 0.33/0.44 & 0.00/0.00 \\
Qwen3.5-9B & MMLU & 0.82/0.84 & 0.53/0.74 & 0.27/0.60 & 0.09/0.00 \\
Qwen3.5-9B & GSM8K & 0.96/0.97 & 0.73/0.93 & 0.37/0.77 & 0.03/0.03 \\
Gemma-4-E4B & MMLU & 0.82/0.82 & 0.72/0.76 & 0.60/0.74 & 0.10/0.42 \\
Gemma-4-E4B & GSM8K & 0.95/0.94 & 0.90/0.96 & 0.90/0.91 & 0.09/0.51 \\
\hline\end{tabular}}
% NEW: consistency wording fix; numerical results unchanged.
\caption{Accuracy with the standard CoT prompt / the simple-words prompt, including the LLM fallback (100 items per cell, one greedy run; Gemma-4-E4B keeps all single-character ASCII tokens on top of the $\alpha$ budget). Instruct checkpoints only.}\label{tab:simple}
\end{table}
\begin{table}[!htbp]\centering\footnotesize\setlength{\tabcolsep}{2.2pt}
\shrinkbox{\columnwidth}{\begin{tabular}{llcccc}\hline
model & task & diff [95\% CI] & finish & finish & acc$|$finish \\
 & & & CoT & simple & CoT / simple \\\hline
Qwen3.5-2B & MMLU & +0.25 [+0.14, +0.36] & 0.20 & 0.80 & 0.75 / 0.54 \\
Qwen3.5-2B & GSM8K & +0.11 [-0.02, +0.23] & 0.39 & 0.86 & 0.64 / 0.50 \\
Qwen3.5-9B & MMLU & +0.33 [+0.22, +0.44] & 0.28 & 0.74 & 0.86 / 0.77 \\
Qwen3.5-9B & GSM8K & +0.40 [+0.28, +0.52] & 0.39 & 0.81 & 0.87 / 0.95 \\
Gemma-4-E4B & MMLU & +0.14 [+0.05, +0.23] & 0.42 & 0.64 & 0.69 / 0.77 \\
Gemma-4-E4B & GSM8K & +0.01 [-0.05, +0.07] & 0.89 & 0.94 & 0.94 / 0.96 \\
\hline\end{tabular}}
\caption{At $\alpha=0.05$: paired difference in accuracy (simple minus CoT, bootstrap over the 100 items), share of outputs that stop before the generation cap, and accuracy among those that stop.}\label{tab:simple2}
\end{table}

\section{LLM-Judge Check of the Outputs}\label{app:judge}
Accuracy can stay high if the extractor finds the answer in garbled text, so two LLM judges (Gemini 2.5 Flash and GPT-5 mini, minimal reasoning effort, same prompt, greedy or default decoding) rated the first 20 items of each task at $\alpha\in\{1,0.1,0.05,0.01,0.001\}$ for the 11 instruct checkpoints (3,300 outputs, 660 per $\alpha$). They saw the output text and the extracted and gold answers, not the question, and rated three yes or no criteria: severe repetition, coherent reasoning, and support for the extracted answer (not correctness); the per-$\alpha$ percentages are given in Section~\ref{sec:robust}. Labels on which they agree poorly (legibility, real words, language; kappa 0.2 to 0.4) are not reported, and a third judge (Ministral-3-14B) is not used. The judges agree well (3,299 outputs; exact agreement and Cohen's kappa: 96\%, 0.93; 92\%, 0.84; 92\%, 0.84). GPT-5 mini rates more outputs coherent (70\% against 58\% at $\alpha=0.05$), so the two bracket the level and show the same fall with $\alpha$. Two model-free checks: repeated 4-grams (0.06, 0.18, 0.31, 0.63 and 0.30 at $\alpha=1$ to 0.001) and words absent from the $\alpha=1$ output vocabulary (0.7\%, 5.8\%, 7.2\%, 14\% and 42\%).

\paragraph{Read of fallback outputs.} We read 100 random outputs whose answer came from the LLM fallback (all 21 checkpoints, CoT, $\alpha\leq0.05$; 2,862 outputs in the pool; first and last 150 to 300 characters each; one reader who knew the gold answer, not blind). The text states the extracted answer in 56 of 100 (exact 95\% interval 46 to 66\%): 33 of 41 on GSM8K and 23 of 59 on MMLU and ARC. Of the 66 correct ones, 40 (61\%, 48 to 72\%) are supported by the text; the rest are mostly a bare option letter in repeated or spelled-out text, so part of the multiple-choice fallback accuracy is a lucky letter, which is why we report parser-only retention. 

\section{Results With and Without Gemma-4}\label{app:gemma}
Gemma-4 keeps the ASCII characters inside its budget (Section~\ref{sec:restricted}); Table~\ref{tab:gemma} repeats the median CoT retention with and without its six checkpoints. Without them the floor is a little lower and the direct-answer contrast does not change.
\begin{table}[!htbp]\centering\footnotesize\setlength{\tabcolsep}{3pt}
\shrinkbox{\columnwidth}{\begin{tabular}{lcccccc}\hline
Checkpoints & $n$ & 0.1 & 0.05 & 0.01 & 0.001 \\\hline
With direct cells, all & 16 & 0.72 & 0.54 & 0.17 & 0.03 \\
\ \ without Gemma-4 & 10 & 0.70 & 0.49 & 0.11 & 0.02 \\
\ \ Gemma-4 only & 6 & 0.83 & 0.63 & 0.26 & 0.04 \\
All checkpoints & 21 & 0.72 & 0.51 & 0.14 & 0.03 \\
\ \ without Gemma-4 & 15 & 0.70 & 0.46 & 0.11 & 0.02 \\
\hline\end{tabular}}
\caption{Median CoT retention (MMLU and ARC) at four values of $\alpha$, with and without the six Gemma-4 checkpoints, whose kept set also holds the ASCII tokens.}\label{tab:gemma}
\end{table}

\section{Failure Census and Examples}\label{app:census}
Table~\ref{tab:census} counts what the CoT outputs look like at $\alpha=0.01$ and $0.001$ for each group of checkpoints: no extractable answer, generation cap reached, and more than half of the 8-grams repeated. Qualitatively, the outputs go from reasoning with distorted spelling at $\alpha=0.01$ to answer-first text that then loops until the cap at $\alpha=0.001$.
\begin{table}[!htbp]\centering\footnotesize\setlength{\tabcolsep}{2.5pt}
\shrinkbox{\columnwidth}{\begin{tabular}{lcccccc}\hline
 & \multicolumn{3}{c}{$\alpha=0.01$} & \multicolumn{3}{c}{$\alpha=0.001$} \\
Group & no ans. & cap & rep. & no ans. & cap & rep. \\\hline
Qwen3.5 instruct & 90 & 90 & 86 & 93 & 86 & 57 \\
Qwen2.5/Qwen3 instruct & 41 & 43 & 43 & 63 & 66 & 51 \\
Llama-3.1 instruct & 90 & 92 & 93 & 99 & 100 & 100 \\
Gemma-4 instruct & 78 & 81 & 72 & 90 & 93 & 94 \\
All base (10) & 75 & 80 & 77 & 82 & 72 & 54 \\
\hline\end{tabular}}
\caption{Failure census of CoT outputs over MMLU, ARC and GSM8K (percent of outputs). No ans.: no answer found by parser or fallback. Cap: generation stopped at the token cap. Rep.: more than half of the 8-grams of the output are repeated.}\label{tab:census}
\end{table}

\section{Details on the GSM8K Difference}\label{app:gsm}
All numbers are from the stored outputs (one greedy run per cell). At $\alpha=0.05$ the difference comes from stopping: 73\% of GSM8K outputs stop before the cap (52\% for MMLU and ARC), and accuracy among those that stop is similar (0.84 on GSM8K, 0.75 on MMLU, 0.88 on ARC). GSM8K outputs are more mathematical (21\% digits or operators against 9 to 10\%) and use fewer distinct words (40 against 83 to 100 per output at $\alpha=1$), but correct and wrong GSM8K outputs have the same math share (difference $-0.00$ [$-0.03$, 0.01]) and the gap stays for items with the same output length; answer-first outputs do not explain it (0\% of correct GSM8K answers at $\alpha=0.05$). Most wrong outputs that hit the cap are word loops (79\% on GSM8K, 85 to 86\% on MMLU and ARC at $\alpha=0.05$; 64\%, 85\% and 84\% at 0.01), and digit or symbol loops are more common on GSM8K (12\% against 6 to 7\% at 0.05; 25\% against 6 to 7\% at 0.01). Longer outputs survive a little less (Spearman $\rho$ between $-0.04$ and $-0.12$); the number of distinct words has no relation to survival ($|\rho|\leq0.07$). These are descriptive counts from 100 items per cell, and the math format and numeric answer of GSM8K are confounded with the task.

\section{Preserved tokens and kept-set size}\label{app:gemmasize}
For Qwen3.5, $N=248{,}044$ ordinary tokens, so $\alpha=0.05$ keeps $12{,}402$; the 33 special tokens are kept on top of the budget and the 243 untrained placeholders are blocked at every $\alpha$. The answer line adds two to six tokens. The random and frequency sets keep 536 ordinary tokens inside the budget (the 7 answer-line tokens, the 96 single printable ASCII characters and the tab, and the 440 whitespace-only tokens, minus 7 counted twice); the lowest-index rule does not reserve them. The inflation $\beta$ is measured on the first 50 items of each task, cutting the text with the allowed token strings (longest match first); for ARC it is 1.24 at $\alpha=0.05$ and 5.0 at $\alpha=0.001$ (Qwen3.5), and the main grid uses the value of the lowest-index rule.

\paragraph{Gemma-4.} Gemma-4 has $N=255{,}893$ after removing 6,227 unused placeholders, and two copies of the 96 single-character ASCII tokens (ids 247 to 364 and 236,743 to 255,968; its encoder uses the second), so an index cut removes the digits, the space and the punctuation already at $\alpha=0.9$. To keep the rule comparable, the 192 ASCII tokens are protected inside the budget (189 take budget slots; the space, the tab and the colon belong to the answer line) and the lowest-index tokens fill the rest, so at $\alpha=0.001$ the kept set has 261 ordinary tokens. For Qwen and Llama-3.1 this rule equals the plain lowest-index rule: the 94 printable ASCII characters other than the space and the tab have ids 0 to 93, and the space and the tab are in the answer-line channel.

\section{Details of the Kept-Set Comparison}\label{app:rules}
The random set keeps the 536 always-kept tokens of Appendix~\ref{app:gemmasize} and draws the rest of the budget uniformly at random (one draw); the frequency set keeps the same 536 and then the most frequent other tokens of a neutral corpus (364 English Wikipedia articles, 15.5 MB, 3.79 million Qwen3.5 tokens, 54,346 distinct, no benchmark text). The inflation $\beta$ for Qwen3.5 at $\alpha=0.05$ is 2.04 (GSM8K) and 3.61 (MMLU) for random, against 1.08 and 1.22 for lowest-index and 1.14 and 1.16 for frequency. Running the random and frequency sets with their own generation caps changes the numbers by at most 0.01.

The 2B lowest-index value in Table~\ref{tab:rules} is a repeat of the main-grid run; the two runs (100 items, GPUs that are not bit-reproducible) differ by $+0.03$ [$-0.03$, 0.10] on GSM8K and $+0.07$ [$-0.01$, 0.16] on MMLU, both intervals including zero, and the 9B lowest-index value is a single run. Outputs without an answer: lowest-index 0.57 (GSM8K) and 0.61 (MMLU) for 2B; random 0.85 and 1.00 (2B) and 0.90 and 0.99 (9B).

Frequency and lowest-index parse different items, so the accuracy within each parsed subset (2B: 0.67 against 0.65 on GSM8K, 0.52 against 0.54 on MMLU) is not a same-item comparison. On the items both rules parse, the frequency set is never worse and is better by 0.04 to 0.13, with no 95\% paired bootstrap interval excluding zero (Table~\ref{tab:matched}).

\begin{table}[!htbp]\centering\footnotesize\setlength{\tabcolsep}{2.5pt}
\shrinkbox{\columnwidth}{\begin{tabular}{lccccc}\hline
$\alpha=0.05$ & Parse rate & Parse rate & Total diff. & Both parsed: diff. \\
 & lowest & freq. & freq. $-$ lowest & freq. $-$ lowest \\\hline
2B GSM8K & 0.43 & 0.52 & $+.07$ [$-.04,.18$] & $+.037$ [$-.111,.185$] \\
2B MMLU & 0.39 & 0.71 & $+.16$ [$.05,.27$] & $+.069$ [$-.103,.276$] \\
9B GSM8K & 0.41 & 0.67 & $+.28$ [$.16,.40$] & $+.061$ [$-.061,.182$] \\
9B MMLU & 0.33 & 0.60 & $+.27$ [$.15,.39$] & $+.130$ [$-.043,.304$] \\
\hline\end{tabular}}
\caption{Frequency set against lowest-index set at $\alpha=0.05$, 100 items per cell. Parse rate: share of outputs with an answer read by the parser. Total difference: accuracy difference over all 100 items. Both parsed: accuracy difference over the items that both rules parse. Intervals: paired bootstrap, 10,000 draws.}\label{tab:matched}

\end{table}

\paragraph{Smaller always-kept set.} Keeping only 25 always-kept tokens (the 7 answer-line tokens, the 10 digits and the letters A to D) with the same budget (Table~\ref{tab:mincrit}): the lowest-index rows are a control, with all intervals including zero. The share of outputs without an answer for the random set falls from 0.85 to 0.30 (2B) and from 0.90 to 0.41 (9B) on GSM8K, and from 1.00 to 0.72 and from 0.99 to 0.92 on MMLU, but accuracy stays low (0.14 at most), and on MMLU the mechanism is not separated from format and stopping. The frequency set on 9B GSM8K goes from 0.33 to 0.55 without an answer ($+0.22$ [$+0.10$, $+0.33$]).

\begin{table}[!htbp]\centering\footnotesize\setlength{\tabcolsep}{2.5pt}
\shrinkbox{\columnwidth}{\begin{tabular}{llcccc}\hline
Model, task & Rule & 536 tokens & 25 tokens & Difference & [95\% interval] \\\hline
2B GSM8K & Lowest & 0.28 & 0.26 & $-.02$ & [$-.09,.05$] \\
 & Random & 0.02 & 0.01 & $-.01$ & [$-.03,.00$] \\
 & Frequency & 0.35 & 0.29 & $-.06$ & [$-.17,.05$] \\
2B MMLU & Lowest & 0.21 & 0.24 & $+.03$ & [$-.06,.12$] \\
 & Random & 0.00 & 0.14 & $+.14$ & [$.08,.21$] \\
 & Frequency & 0.37 & 0.43 & $+.06$ & [$-.05,.17$] \\
9B GSM8K & Lowest & 0.37 & 0.29 & $-.08$ & [$-.16,.00$] \\
 & Random & 0.01 & 0.00 & $-.01$ & [$-.03,.00$] \\
 & Frequency & 0.65 & 0.39 & $-.26$ & [$-.37,-.14$] \\
9B MMLU & Lowest & 0.23 & 0.20 & $-.03$ & [$-.12,.05$] \\
 & Random & 0.01 & 0.06 & $+.05$ & [$.00,.10$] \\
 & Frequency & 0.50 & 0.44 & $-.06$ & [$-.16,.04$] \\
\hline\end{tabular}}
\caption{CoT accuracy at $\alpha=0.05$ with 536 and with 25 always-kept tokens, same budget. Difference: 25 tokens minus 536 tokens.}\label{tab:mincrit}

\end{table}

\section{Figure for the Kept-Set Analysis}\label{app:tokensfig}
The panels give the measurements behind Section~\ref{sec:tok}: the kept-set size at each $\alpha$, with the median rank of the 1000 most frequent English words (dotted); the share of the tokens of the unrestricted CoT outputs that each checkpoint can still write (17 checkpoints); and CoT VCAR against that share. The points at a fixed $\alpha$ show no clear trend, so word coverage and own-output coverage do not explain which checkpoints break first.

\begin{figure*}[!b]\centering\includegraphics[width=0.62\textwidth]{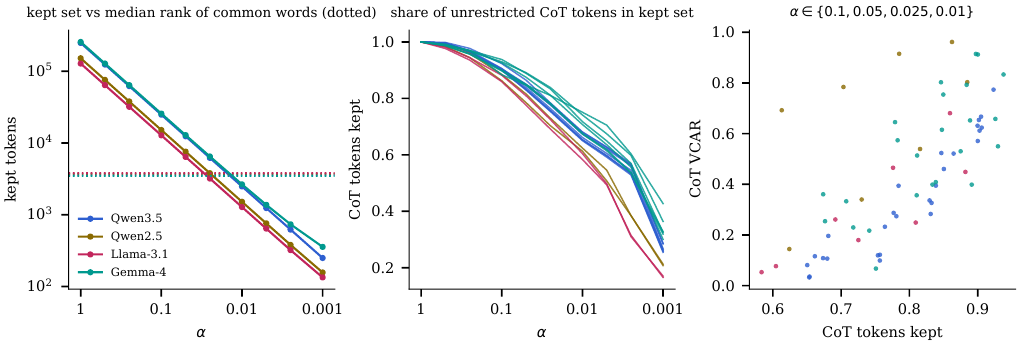}\caption{Left: number of kept tokens against $\alpha$, with the median rank of the 1000 most frequent English words (dotted). Middle: share of the tokens of the unrestricted CoT outputs that are in the kept set (17 checkpoints). Right: CoT VCAR against that share for four values of $\alpha$.}\label{fig:tokens}
\end{figure*}

\end{document}